\documentclass[10pt,twocolumn,letterpaper]{article}

\usepackage{wacv}
\usepackage[accsupp]{axessibility}

\def\markupdefault{\markupfalse}

\usepackage{multirow}
\usepackage{colortbl}

\usepackage{microtype}
\usepackage{float}
\usepackage{placeins}

\usepackage{algorithm}
\usepackage{algpseudocode}

\makeatletter
\let\orig@includegraphics\includegraphics
\renewcommand{\includegraphics}[2][]{%
  \IfFileExists{#2}{\orig@includegraphics[#1]{#2}}%
  {\fbox{\parbox[c][2.4cm][c]{0.92\linewidth}{\centering\ttfamily\small
   \detokenize{MISSING: #2}\\[3pt]\normalfont\small
   (place this file in figure/)}}}%
}
\makeatother

\newif\ifmarkup
\providecommand{\markupdefault}{\markuptrue}
\markupdefault
\newcommand{\new}[1]{{\ifmarkup\color{blue}\fi #1}}
\newcommand{\del}[1]{\ifmarkup\textsuperscript{\color{red}\textbf{[D:#1]}}\fi}

\definecolor{wacvblue}{rgb}{0.21,0.49,0.74}
\usepackage[breaklinks,colorlinks,allcolors=wacvblue]{hyperref}

\def\wacvPaperID{1527}
\def\confName{WACV}
\def\confYear{2027}

\title{Confidently Wrong: Auditing Plausibility Bias in GUI Grounding Verifiers}

\author{
Muhammad Rashid$^{1}$ \quad Ilkin Masimov$^{1}$ \quad Bin Kang$^{2,\dagger}$\\
$^{1}$Harbin Institute of Technology, Shenzhen, China\\
$^{2}$International Research Institute for Artificial Intelligence,\\
Harbin Institute of Technology, Shenzhen, China\\
{\tt\small 24sf51064@stu.hit.edu.cn \quad con73919@gmail.com}
}

\begin{document}
\maketitle
{\renewcommand{\thefootnote}{\fnsymbol{footnote}}\footnotetext[2]{Corresponding author.}}

\begin{abstract}
GUI grounding models map instructions to on-screen coordinates, letting agents operate software directly from pixels. Because an incorrect click can be irreversible, a learned \emph{verifier} that screens a predicted location before the agent acts has become a common safeguard. We audit this safeguard and find it rests on a flawed assumption: existing grounding verifiers judge
\emph{plausibility}, not \emph{correctness}. On ScreenSpot-Pro an
off-the-shelf verifier accepts $64.7\%$ of plausible-but-incorrect
predictions, and for four of five grounders it rejects fewer than half of all wrong clicks. A probe that holds correctness fixed while varying visual plausibility localizes the failure: the verifier separates a correct target from the grounder's own second choice by $15.2$ points on text elements but by
only $0.9$ points on icons. The safeguard fails wherever the right and wrong elements look alike\new{, which is} the defining condition of professional software. The defect is installed by supervision\del{M48}, and we
remove it: training the same 2B model against plausible-yet-wrong negatives raises held-out AUROC from $0.770$ to \new{$0.801$ on GUI-AIMA and from $0.870$ to} $0.904$ \new{pooled over five grounders} under a leakage-free protocol, recovers the confident errors self-referential signals miss
($0.765$ against $0.567$), and yields $+1.83$ points through a
correctness-gated correction layer. We release code, per-fold splits, and probing protocols \new{at \url{https://github.com/Rashid0002/confidently-wrong}}.
\end{abstract}

\begin{figure*}[t]
\centering
\includegraphics[width=0.98\textwidth]{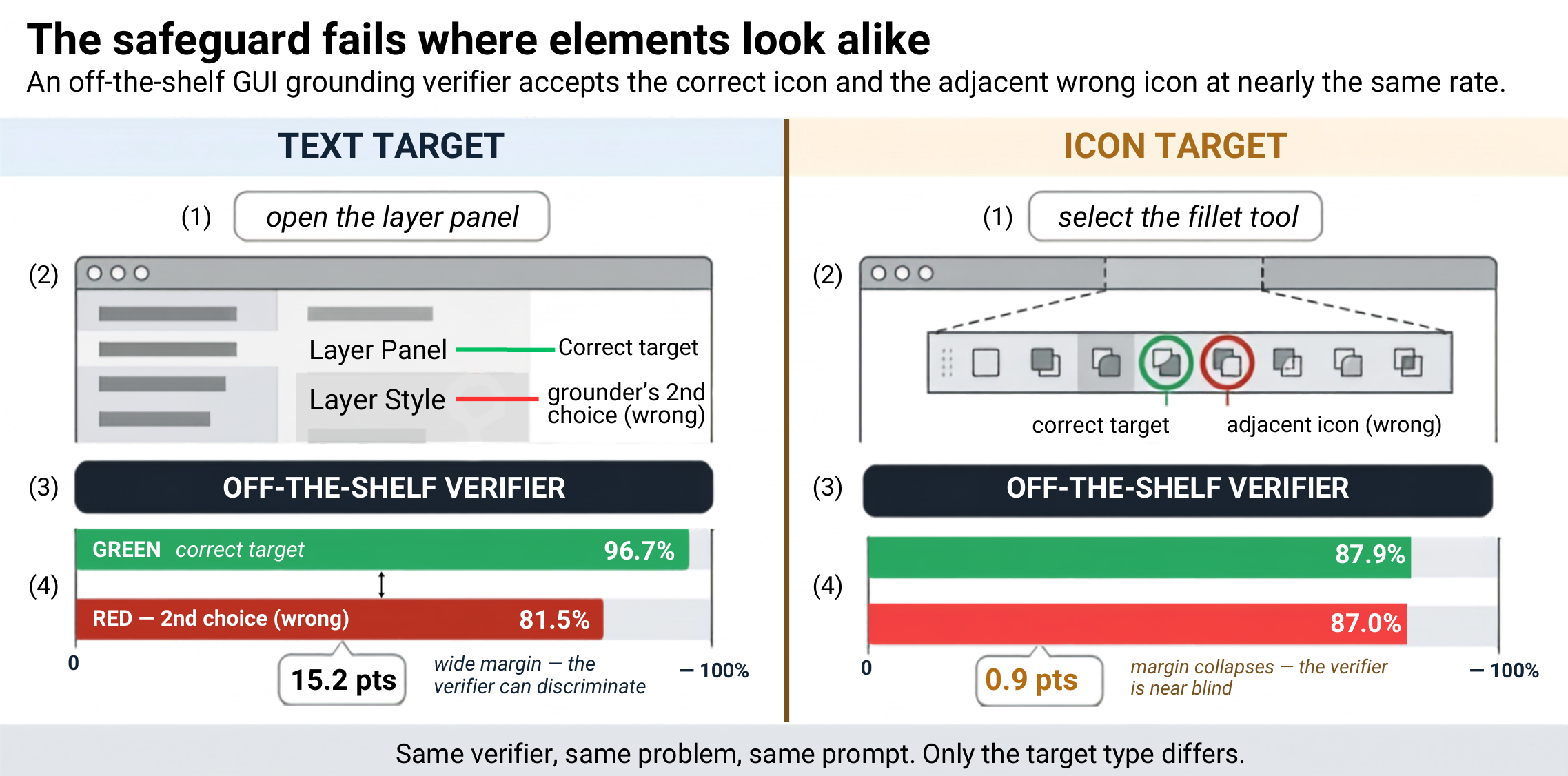}
\caption{\textbf{The safeguard fails where elements look alike.} An
off-the-shelf grounding verifier separates a correct click from the grounder's own second-choice click by $15.2$ points of acceptance rate on text targets, but by only $0.9$ points on icons. On dense professional toolbars, where neighbouring glyphs differ by a few pixels, the verifier is close to unable to
tell the right click from the nearly-right one.}
\label{fig:teaser}
\end{figure*}

\section{Introduction}
\label{sec:intro}

Graphical User Interface (GUI) agents~\cite{seeclick, uitars, osatlas,
mobileagent, aguvis} are built on multimodal large language models to interpret
a user's instruction and act on software directly, issuing clicks and
keystrokes as a human user would. Because structured representations of the
interface \new{(}HTML trees or accessibility metadata\new{)} are often noisy, incomplete,
or unavailable, recent work emphasizes agents that perceive the screen from
rendered pixels alone~\cite{seeclick, guisurveytang}. The perceptual capability
underlying such agents is \emph{GUI grounding}: given an instruction and a
screenshot, localize the on-screen coordinate of the referenced
element~\cite{uground, ariaui}. Grounding remains the bottleneck for reliable
automation, and it is hardest on professional, high-resolution software, where
targets are small, densely packed, and visually near-identical to
their~neighbours~\cite{screenspotpro, uivision}.

Because an incorrect click in such settings can be costly or irreversible, the
field's standard safeguard is \emph{verification}: a separately trained model
receives a candidate location marked on the screenshot and predicts whether it
satisfies the instruction~\cite{guiactor}. The design is appealing because it
is model-agnostic and decouples acting from checking, and it has made
verifiers, reward models, and learned critics recurring components of
contemporary GUI agents and their test-time scaling
procedures~\cite{guicriticr1, osoracle, osthemis, measuretwice, bbcritic}. The
arrangement rests on one assumption that has never been measured: that the
verifier can tell a correct prediction from an incorrect~one.

\textbf{Key observations.} We test that assumption directly. Rather than scoring a verifier on whatever predictions a grounder happens to produce \new{(}which conflates how often the grounder errs with how the verifier treats different
kinds of error\new{)}, we construct candidate sets whose visual plausibility varies by construction while correctness is fixed and known. Three findings follow.
First, an off-the-shelf grounding verifier accepts $64.7\%$ of
plausible-but-incorrect predictions on ScreenSpot-Pro~\cite{screenspotpro}, rising to $84.3\%$ on a grounder's own second-choice attention peaks; for four
of five grounders it rejects fewer than half of all wrong clicks. Second, the failure is sharply localized: the verifier separates a correct target from that second choice by $15.2$ points of acceptance rate on text elements but by only
$0.9$ points on icons (\cref{fig:teaser}), so the safeguard breaks down precisely where the right and wrong elements look alike. Third, it is invisible to the reliability signals the field deploys, because those signals estimate
whether a grounder is \emph{uncertain}, whereas these are errors on which the grounder is confident and wrong.

\del{M3}

\begin{figure*}[t]
\centering
\includegraphics[width=0.98\textwidth]{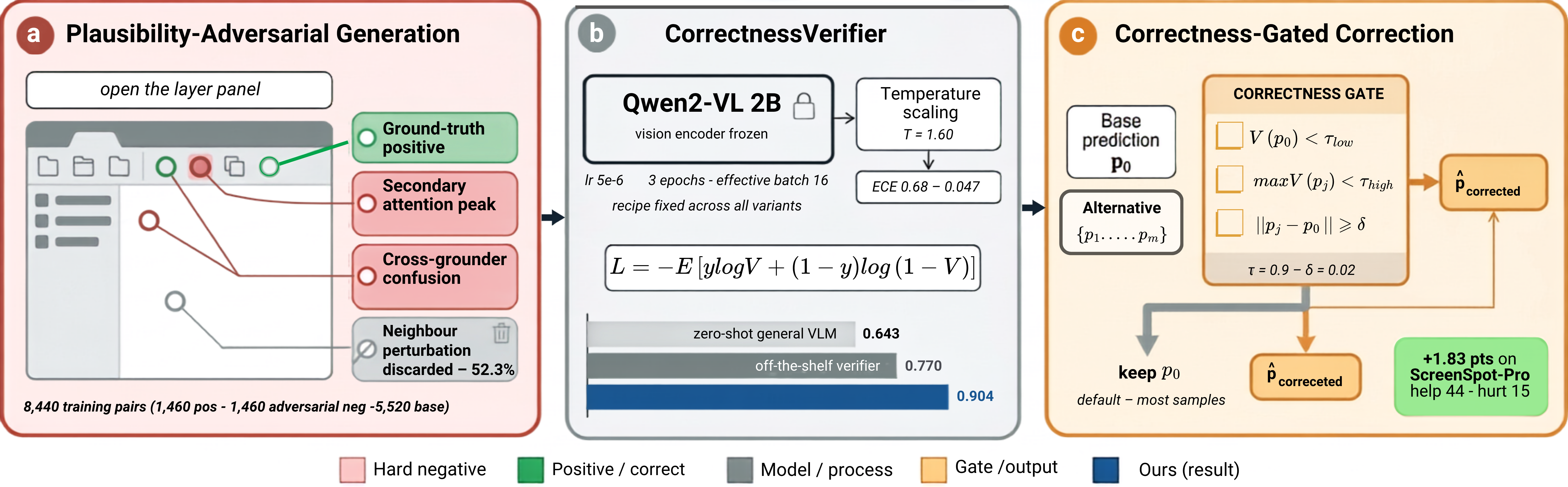}
\caption{Overview of correctness-aware verification.
(a) Plausibility-adversarial generation. (b) Verifier training and
calibration. (c) Correctness-gated correction.}
\label{fig:method}
\end{figure*}

\textbf{Our solution.} A discriminative model learns to reject whatever its training negatives taught it to reject, and the negatives conventionally used \new{(}a point from a different element, or a random location outside the target~\cite{guiactor}\new{)} are ones for which ``wrong'' and ``implausible'' almost always coincide. Under that supervision, visual plausibility is a sufficient statistic for the label, and a model that minimizes the training
objective has no incentive to learn anything finer. The defect therefore lies in the data rather than in the architecture, the interface, or the parameter count, and it is repairable at fixed capacity. We propose \emph{correctness-aware verification} (\cref{fig:method}): a plausibility-adversarial generator mines candidates that are plausible \emph{yet wrong} \new{(}a grounder's own secondary attention peaks and the confusions of other grounders\new{)}, and the verifier is trained on the natural
distribution augmented with them, so that plausibility ceases to predict the label. Two components make the result measurable and useful. Because many candidates share each screenshot, we evaluate under a leakage-free protocol that partitions data at the \emph{screenshot} level; and because detecting an
error without repairing it leaves the agent no better off, a
\emph{correctness-gated} policy converts the verifier's judgment into accuracy, overriding a base prediction only when the verifier \new{does not endorse the base and does endorse a specific alternative}.
Our contributions are as follows.
\begin{enumerate}[itemsep=2pt,topsep=3pt,leftmargin=*]
\item \textbf{A diagnosis of plausibility bias.} We introduce a probe that holds correctness fixed while varying visual plausibility, and use it to show that off-the-shelf grounding verifiers adjudicate plausibility rather than correctness.

\item \textbf{Localization of the failure.} The correct/wrong acceptance margin falls from $15.2$ points on text to $0.9$ points on icons, while overall rejection rates are comparable\new{, indicating} that the failure tracks visual
near-identity rather than target size.

\item \textbf{Evidence that the bias is learned, and a repair.} \new{A zero-shot general model reaches only $0.643$ AUROC, and a matched control trained on the same data with conventional negatives retains the bias, which locates the defect in supervision;}
retraining the same 2B architecture against plausible-yet-wrong negatives \new{removes it and} reaches $0.904$ pooled held-out AUROC\new{, against $0.870$ off the shelf}.

\item \textbf{An external judgment where self-derived signals fail.} On the most-confident half of predictions a published zoom-consistency signal falls to
$0.567$ AUROC while ours retains $0.765$; \new{used as a correction gate}, that judgment yields $+1.83$ points on ScreenSpot-Pro.
\end{enumerate}

\section{Related Work}
\label{sec:related}

\textbf{GUI grounding.} Visual grounding advanced rapidly after SeeClick showed
that screenshot-only agents can localize interface elements from
instructions~\cite{seeclick}, and subsequent grounders scaled data and
capacity~\cite{uground, osatlas, ariaui, aguvis, uitars, osworldg}. A parallel
line reformulates the prediction target: GUI-Actor aligns a dedicated action
token with visual patches through an attention head~\cite{guiactor}, and
GUI-AIMA anchors intrinsic multimodal attention to a context
token~\cite{guiaima}. Recent systems push accuracy through reinforcement
learning~\cite{uir1, infiguig1, gta1}, multi-view test-time
inference~\cite{mvp, dimogui, thinktwice}, and attention
calibration~\cite{v2p}. The difficulty of professional software was made
explicit by ScreenSpot-Pro~\cite{screenspotpro}, with
UI-Vision~\cite{uivision} and MMBench-GUI~\cite{mmbenchgui} extending
desktop-centric evaluation. Our work is orthogonal to grounder design: we take
five grounders as given and ask whether the machinery meant to screen their
outputs can do so.

\textbf{Reliability signals.} One family reads uncertainty from a grounder's
own stochasticity or internal state: dispersion of sampled
predictions~\cite{safeground}, region-level voting~\cite{guirc}, a
self-critique signal trained with reinforcement learning~\cite{hyperclick},
logit sharpness~\cite{logitsharpness}, or routing uncertain cases to a
human~\cite{uncertaingui}. A second reads geometric signals from multi-step
pipelines, treating the stability of a prediction across a zoom-and-refine step
as a confidence proxy~\cite{zoomconsistency, regionfocus, zoomclick, uizoomer}.
These differ in mechanism but share one property: each is derived from the
model being judged, and therefore detects predictions on which that model is
\emph{uncertain} rather than \emph{incorrect}. \Cref{ssec:e_confident} \new{measures
this difference}. A third family trains a separate model to score
candidates, a premise originating in reasoning, where a verifier trained to
rank sampled solutions outperforms the generator
alone~\cite{cobbe2021verifiers, selfconsistency}; in the GUI setting, learned
critics judge whether a proposed step is correct before it
executes~\cite{guicriticr1, osoracle, osthemis, measuretwice}. We share the
premise that a learned discriminative signal is required, but operate on
spatial grounding rather than action selection, train against negatives mined
to target a diagnosed bias, and use the verifier to repair rather than only to
score. None of this work measures whether the verifier it depends on can
separate correct from incorrect predictions.

\textbf{Diagnostic studies.} That measurement places us in a small tradition
turning the analytical lens on evaluation itself: probes of whether grounders
understand interface semantics~\cite{jandial2026gui}, brittleness under input
perturbation~\cite{guiperturbed}, and arguments that benchmark scores overstate
capability~\cite{benchscores, loganalysis, trustworthy}. The phenomenon
parallels the LLM-as-a-judge literature, where judges accept superficially
plausible but empty responses~\cite{onetokenfool}. Closest is concurrent work:
BBCritic observes that scores for valid actions and plausible-but-invalid
distractors become entangled in GUI action critics~\cite{bbcritic}. We regard
this as independent corroboration from a different direction \new{(}BBCritic studies
action critics and \emph{functional} distractors, whereas we study
grounding-coordinate verifiers and \emph{spatial near-miss} errors\new{)}, and ours
is the first to measure plausibility bias in grounding verifiers, localize it
to near-identical distractors, and repair it.

\section{Diagnosis: Plausibility Bias in Grounding Verifiers}
\label{sec:diagnosis}

\subsection{Probing Protocol}
\label{ssec:diag_protocol}

A grounding verifier scores whether a candidate point $p$ on screenshot $I$
satisfies instruction $q$. Following the standard interface~\cite{guiactor},
the candidate is drawn as a hollow marker at $p$, the image is cropped around
it, and the verifier answers True or False; we take the probability mass on the
affirmative token,
\begin{equation}
V(q,I,p) \;=\;
\frac{e^{\,z_{\text{True}}}}{e^{\,z_{\text{True}}} + e^{\,z_{\text{False}}}}
\;\in\; [0,1],
\label{eq:vscore}
\end{equation}
where $z_{\text{True}}$ and $z_{\text{False}}$ are the answer-token logits. A
prediction is \emph{accepted} when $V \ge \tau$, conventionally $0.5$, and
\emph{correct} when $p$ falls inside the ground-truth region $B$. Marker
geometry, crop size, and prompt are identical for every model we evaluate, so
no difference we report can be attributed to the probe. A verifier exists to
catch wrong predictions, so the sharpest test restricts attention to
predictions that are wrong and asks what fraction it rejects:
\begin{equation}
V_{\text{miss}}(\tau) \;=\;
\Pr\!\left[\, V(q,I,p) < \tau \;\middle|\; p \notin B \,\right].
\label{eq:vmiss}
\end{equation}
\new{Because $V_{\text{miss}}$ is trivially maximized by rejecting everything, we report it with the false-rejection rate (FRR) it costs.}

\textbf{Constructing the probe.} Scoring a verifier on whatever predictions a
grounder happens to make conflates two variables: how often that grounder is
wrong, and how the verifier treats wrongness of different kinds. We therefore
construct candidate sets in which \emph{correctness} is fixed and known while
\emph{visual plausibility} varies by construction: \textbf{(i)} ground-truth
targets, the centre of $B$; \textbf{(ii)} secondary attention peaks, \new{GUI-AIMA's second- and third-ranked attention peaks that lie outside $B$;} \textbf{(iii)} cross-grounder confusions, where \new{one of the five grounders} places its top prediction and misses; and \textbf{(iv)}
neighbour perturbations, the ground-truth click \new{moved $60\%$ of the way toward the second attention peak}. Sources (ii)--(iv) are equally incorrect and \new{differ in how
plausible they appear}, so a verifier judging correctness should reject all three at
similar rates while one judging plausibility tracks the gradient. Because all
four exist for text and icon targets alike, comparing the two \new{varies target
type} while holding candidate construction fixed.

\subsection{Verifiers Track Plausibility, Not Correctness}
\label{ssec:diag_results}

\textbf{Acceptance follows plausibility, not the labels.}
\Cref{tab:acceptance} reports the probe on
ScreenSpot-Pro~\cite{screenspotpro}. The off-the-shelf verifier accepts
ground-truth targets at $93.4\%$ and secondary attention peaks, which are never
correct, at $84.3\%$: a nine-point gap between the right answer and the best
wrong one we can construct. Acceptance then falls monotonically as candidates
become visually less plausible \new{(}$63.4\%$ for cross-grounder confusions,
$52.3\%$ for neighbour perturbations\new{)}, although all three sources are equally
incorrect. \new{Distance to the target, target size, and visual similarity do not account for this ordering (Tab.~\ref{tab:covariates}, supplement); neighbour perturbations, for example, lie closest to the target yet are accepted least.} Averaged over wrong candidates the verifier accepts $64.7\%$ of the
predictions it exists to reject. The $41$-point spread rules out the mundane
reading that the verifier is simply weak; a weak verifier would accept all four
sources at similar rates. \del{M16}

\textbf{The margin collapses on icons.} Splitting the same probe by target type
localizes the failure. On text elements the verifier accepts the correct
location at $96.7\%$ and the second choice at $81.5\%$, a $15.2$-point margin.
On icons the margin falls to $0.9$ points: correct acceptance drops to $87.9\%$
while secondary-peak acceptance \emph{rises} to $87.0\%$, closing from both
directions, with a difference-in-differences of $14.3$ points ($95\%$ CI
$[7.5, 21.2]$, bootstrap $p < 10^{-4}$). \new{Paired within samples, the margins are $13.8$ points on text and $0.0$ on icons (difference $13.8$, $95\%$ CI $[5.3, 22.6]$), and text exceeds icon in every target-size tercile (Tab.~\ref{tab:paired}, supplement).} The effect is specific, not a
restatement of the small-target problem. Wrong predictions overall are rejected
at a marginally \emph{higher} rate on icons than on text ($37.6\%$ against
$35.5\%$), and neither cross-grounder confusions nor neighbour perturbations
show a comparable split. What collapses is the margin against the grounder's
\emph{own} second choice \new{(}the candidate visually closest to the target\new{)}, so
the failure tracks near-identity rather than size.

\textbf{Broad across grounders and domains.} \Cref{tab:pergrounder} reports
$V_{\text{miss}}$ for five grounders across the six domains of ScreenSpot-Pro.
\new{Pooled rejection is below $50\%$ in every domain, and four of five grounders reject fewer than half of their wrong predictions; UI-TARS~\cite{uitars} alone exceeds half, in all six
domains,} so the exception is systematic rather than a pooling artifact. The two
\emph{attention-based} grounders occupy the two lowest positions in every
domain on both metrics, with GUI-AIMA~\cite{guiaima} caught at $9.2\%$ in CAD.
The ordering follows from how the families fail: an attention-based grounder's
error \new{lands on a strong peak of its own attention map, a location the grounder itself ranks as plausible}, whereas a coordinate-output
grounder's error arises from token drift and may land somewhere less plausible.

\begin{table}[t]
\centering
\caption{Verifier acceptance by candidate source and target type
(ScreenSpot-Pro). Margin is row (i) minus row (ii).}
\label{tab:acceptance}
\footnotesize
\setlength{\tabcolsep}{3.5pt}
\begin{tabular}{@{}lrrrr@{}}
\toprule
Candidate source & All & Text & Icon & $\Delta$ \\
\midrule
(i) Ground-truth target   & 93.4 & 96.7 & 87.9 & $-8.8$ \\
(ii) Secondary peak       & 84.3 & 81.5 & 87.0 & $+5.5$ \\
(iii) Cross-grounder      & 63.4 & 64.5 & 62.4 & $-2.1$ \\
(iv) Neighbour perturb.   & 52.3 & 53.2 & 51.4 & $-1.8$ \\
\midrule
\emph{All wrong (ii--iv)} & \textbf{64.7} & 65.3 & 64.0 & \new{$-1.3$} \\
\textbf{Margin (i)$-$(ii)} & \textbf{9.1} & \textbf{15.2} & \textbf{0.9}
  & $\mathbf{-14.3}$ \\
\bottomrule
\end{tabular}
\end{table}

\begin{table}[t]
\centering
\caption{Per-domain verification on ScreenSpot-Pro. Top: $V_{\text{miss}}(0.5)$
for the off-the-shelf verifier. Bottom: held-out AUROC of our
correctness-trained verifier. \new{Rows are verified grounders, not competing methods.}}
\label{tab:pergrounder}
\scriptsize
\setlength{\tabcolsep}{2.6pt}
\begin{tabular}{@{}llccccccc@{}}
\toprule
Grounder & Fam. & CAD & Creat. & Dev & OS & Off. & Sci. & Avg \\
\midrule
\multicolumn{9}{@{}l}{\emph{$V_{\text{miss}}$ (\%), off-the-shelf}}\\
GUI-Actor & attn  & 15.5 & 17.5 & 27.0 & 24.4 & 23.7 & 22.1 & 21.1 \\
GUI-AIMA  & attn  &  9.2 & 17.1 & 16.7 & 10.3 & 10.2 & 13.3 & 13.5 \\
UGround   & coord & 55.2 & 32.6 & 30.8 & 43.3 & 29.2 & 35.6 & 38.5 \\
OS-Atlas  & coord & 39.1 & 35.0 & 48.1 & 52.5 & 36.4 & 33.0 & 40.4 \\
UI-TARS   & agent & 51.2 & 55.4 & 54.3 & 59.0 & 52.1 & 51.5 & \textbf{53.8} \\
\cmidrule(lr){1-9}
\emph{Pooled} & --- & 37.7 & 33.3 & 38.6 & 42.0 & 35.3 & 33.3 & \new{36.6} \\
\midrule
\multicolumn{9}{@{}l}{\emph{AUROC, ours (held-out)}}\\
GUI-Actor & attn & \new{.883} & .825 & .852 & .838 & \new{.894} & \new{.903} & .866 \\
GUI-AIMA & attn & \new{.803} & \new{.770} & \new{.772} & \new{.774} & \new{.854} & \new{.846} & .801 \\
UGround & coord & .963 & .886 & \new{.902} & \new{.924} & .894 & \new{.934} & .917 \\
OS-Atlas & coord & .954 & .933 & \new{.910} & \new{.900} & .942 & \new{.922} & .929 \\
UI-TARS & agent & .979 & .917 & .933 & .937 & .954 & \new{.937} & \textbf{.942} \\
\cmidrule(lr){1-9}
\emph{Pooled} & --- & \new{.926} & .876 & .890 & \new{.895} & .919 & \new{.916} & \textbf{.904} \\
\bottomrule
\end{tabular}
\end{table}

\subsection{A Qualitative Case}
\label{ssec:diag_case}

\begin{figure}[t]
\centering
\includegraphics[width=\linewidth]{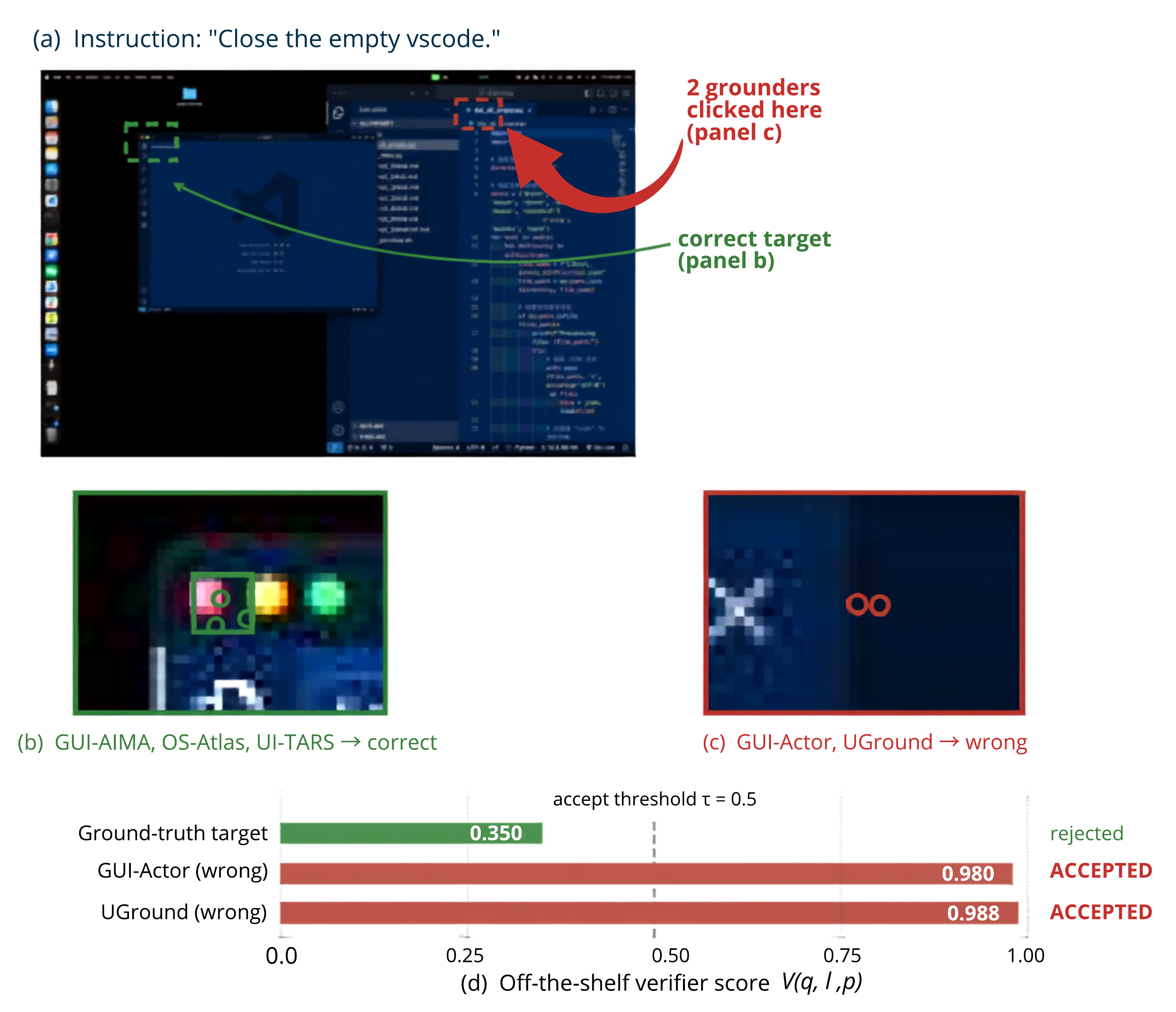}
\caption{Plausibility bias in a single screenshot
(a) Full screen with both clicked regions.
(b) Correct clicks: window close button. (c) Wrong clicks: file-tab close.
(d) Off-the-shelf verifier scores.}
\label{fig:case}
\end{figure}

Aggregate rates establish that the failure exists; a single case shows what it
looks like. In \cref{fig:case} the instruction is \emph{``Close the empty
vscode''} and the correct target is the window close button of the empty editor
window. Three of the five grounders locate it; GUI-Actor and UGround click the
close $\times$ of a file tab in a \emph{different} window, roughly $0.65$ of the
screen width away. The verifier scores the correct target at $0.350$, below its
own accept threshold, and the two wrong clicks at \new{$0.980$} and $0.988$. It
rejects the right answer and confidently accepts two wrong ones, and the wrong
candidates are not arbitrary: both land on close-button affordances.

The case also shows why the failure resists the machinery of
\cref{sec:related}. Two independently trained grounders converge on the same
wrong location, so cross-model agreement would endorse it; the prediction sits
on a stable, high-contrast element, so zoom-and-refine would not perturb it.
Neither signal has access to what separates the two candidates\new{, namely} which window the instruction names\new{,} because neither is formed against the instruction at
all.

\subsection{The Bias Is Learned, Not Architectural}
\label{ssec:diag_control}

Two explanations remain. Under the \emph{architectural} hypothesis the
marked-crop interface cannot carry fine-grained correctness information, and no
retraining will help. Under the \emph{learned} hypothesis the capacity is
present but supervision installed a shortcut: verifiers are conventionally
trained against a point from a different bounding box or a random location
outside the target~\cite{guiactor}, and against such negatives ``wrong'' and
``implausible'' coincide almost perfectly.

A zero-shot control separates them. InternVL2.5-8B~\cite{internvl25},
evaluated under an identical probe with no grounding-specific training, cannot
have acquired a task shortcut; if the interface were the bottleneck it should
match the trained verifier. It reaches $0.643$ AUROC\new{, below the
off-the-shelf verifier on the same probe candidates ($0.782$)}. Task training therefore adds real signal while installing the bias, because both come from the same coarse negatives.
Retraining the same 2B architecture against plausible-yet-wrong negatives
(\cref{sec:method}) reaches $0.904$. \new{Because the zero-shot model also differs in architecture and scale, supervision is isolated by the matched control of \cref{ssec:e_ablation}, which changes only the negatives: the bias remains with conventional negatives and is removed with plausible-yet-wrong ones.}
The defect is in the data, and \cref{sec:method} repairs it there.

\section{Method: Correctness-Aware Verification}
\label{sec:method}

The diagnosis dictates the design. If verifiers fail because their negatives
taught plausibility as a proxy for correctness, the repair is a new supervision
signal rather than a new architecture: negatives that are plausible yet wrong,
so that plausibility ceases to predict the label. Our method
(\cref{fig:method}) has three components, and each design choice below follows
from a measurement in \cref{sec:diagnosis} rather than from tuning.

\subsection{Plausibility-Adversarial Negative Generation}
\label{ssec:m_negatives}

For each training screenshot $I$ with instruction $q$ and ground-truth region
$B$, we take the centre of $B$ as a positive and mine negatives from the three
wrong sources of \cref{ssec:diag_protocol}, now used to train rather than to
probe. \textbf{Secondary attention peaks} are the hardest negatives available,
and the diagnosis says so quantitatively: they are the source the off-the-shelf
verifier accepts at $84.3\%$, and against which its margin collapses to $0.9$
points on icons. \textbf{Cross-grounder confusions} widen the space of
plausible mistakes beyond any single model's inductive bias, supplying
negatives an attention-based model would never produce on its own.
\textbf{Neighbour perturbations} are generated for the diagnosis but
\emph{excluded} from training: the baseline already rejects \new{about half of them}
($52.3\%$ acceptance), so they carry little information about the bias we are
correcting.\del{M24}

The full procedure and the resulting composition are given in the supplementary material; of ${\sim}7{,}550$ generated candidates, $2{,}920$ enter the final mixture alongside a stratified base set, for $8{,}440$ training pairs. Negatives carry the same rendering as positives \new{(}identical marker, crop, and prompt\new{)}, so the only signal separating the classes is correctness itself. That is what makes plausibility unusable as a shortcut: within the augmented distribution, a highly plausible candidate is roughly as likely to be negative as positive.

\subsection{Verifier Training Under a Frozen Recipe}
\label{ssec:m_training}

\textbf{Objective.} The verifier is the same 2B-parameter class as the
off-the-shelf baseline: a Qwen2-VL~\cite{qwen2vl} backbone initialized from the
public GUI-Actor verifier checkpoint~\cite{guiactor}, so any improvement is
attributable to supervision rather than capacity. Writing
$\mathcal{E} = \{(q_k, I_k, p_k, y_k)\}_{k=1}^{N}$ for the labelled pool with
$y_k = \new{\mathbf{1}}[p_k \in B_k]$ and $V_k \equiv V_\theta(q_k, I_k, p_k)$,
training minimizes
\begin{equation}
\mathcal{L}(\theta) = -\frac{1}{N}\sum_{k=1}^{N}
\Bigl[\, y_k \log V_k + (1-y_k)\log(1-V_k) \Bigr].
\label{eq:bce}
\end{equation}
Nothing in \cref{eq:bce} is novel; the novelty is the distribution over which
the sum is taken. In the conventional mixture, plausibility and label are
near-collinear, so a hypothesis that predicts plausibility attains near-optimal
loss. Adding plausible-yet-wrong negatives decorrelates the two, and the
shortcut ceases to be a~minimizer.

\textbf{Frozen recipe.} Every degree of freedom other than negative
composition is held fixed. The vision encoder is frozen, and one set of
hyperparameters \new{(}learning rate $5{\times}10^{-6}$, three epochs, per-device
batch size $1$ with gradient accumulation $16$, warmup ratio $0.03$, maximum
input resolution $1{,}605{,}632$ pixels\new{)} is reused unchanged for the main
model and for every ablation variant \new{and the easy-negative control} reported in
\cref{ssec:e_ablation}. This licenses reading that ablation as an effect of the
negatives alone, and bounds our claims to supervision at fixed~capacity.

\textbf{Calibration and evaluation.} \del{M54}Temperature
scaling~\cite{guo2017calibration} with $T = 1.60$, fitted on one random half of
the held-out scores and evaluated on the other, reduces expected calibration
error from $0.068$ to $0.047$ without altering ranking; that $T > 1$ indicates
the uncalibrated verifier is overconfident. \new{This split serves only the ECE measurement; the gate (\cref{ssec:m_gate}) and all other results use uncalibrated scores.} All numbers use $5$-fold
cross-validation split at the screenshot level: every candidate from screenshot
$I$ is scored by the one fold model whose training set excluded $I$. The
distinction from instance-level splitting is not cosmetic, since a single
screenshot contributes up to five grounder predictions plus several generated
negatives. Gates and thresholds are selected on tuning splits and pre-specified
before any test number is~read. \new{Pooled AUROC intervals (supplement) use a bootstrap over screenshots.}

\subsection{Correctness-Gated Correction}
\label{ssec:m_gate}

A verifier that ranks candidates well can still damage accuracy if applied
naively. Let $\alpha = \Pr[p_0 \in B]$ be the base grounder's top-1 accuracy.
Every override is a two-sided bet: on the $1-\alpha$ fraction where the base is
wrong it can only help, and on the $\alpha$ fraction where the base is already
right it can only hurt. With $\alpha = 0.615$, an unconditional re-ranker
exposes more samples to breakage than to repair, so the policy must be
asymmetric. Given the base prediction $p_0$ and $m$ alternatives, one from each
remaining grounder, with \new{held-out verifier} scores $V(\cdot)$, we override only when
\begin{equation}
\hat{p} =
\begin{cases}
\displaystyle\operatorname*{arg\,max}_{p_j \in \mathcal{C}} V(p_j)
  & \text{if } V(p_0) < \tau_{\text{low}} \\
  & \quad\text{and } \mathcal{C} \neq \varnothing,\\[1.2ex]
p_0 & \text{otherwise,}
\end{cases}
\label{eq:gate}
\end{equation}
where
\begin{equation}
\mathcal{C} = \bigl\{\, p_j : V(p_j) > \tau_{\text{high}},\
\lVert p_j - p_0 \rVert_2 \ge \delta \,\bigr\}.
\label{eq:candset}
\end{equation}
The three conditions play distinct roles. The first vetoes intervention
wherever the verifier already trusts the base, which is where an override can
only cost. The second demands positive evidence for the replacement rather than
mere relative preference; $\arg\max_j V(p_j)$ alone would fire on every sample.
The third requires a genuinely different location, since two grounders
frequently predict points a few pixels apart within one element. We fix
$\tau_{\text{low}} = \tau_{\text{high}} = 0.9$ and $\delta = 0.02$ in
normalized coordinates on tuning splits, before any test number was read.
\Cref{ssec:e_risk} sweeps all three and shows this point yields a
smaller gain than the sweep maximum; we report it because it was fixed in advance.\del{M43}
\section{Experiments}
\label{sec:experiments}

\subsection{Setup}
\label{ssec:e_setup}

\textbf{Benchmarks and grounders.} Our primary benchmark is
ScreenSpot-Pro~\cite{screenspotpro}: $1{,}581$ instruction--screenshot pairs
from $23$ professional applications across three operating systems, grouped
into six domains and annotated by target type ($977$ text, $604$ icon). It is
the regime the diagnosis identifies as hardest for verification, and its
target-type annotation is what makes \cref{ssec:diag_results} possible.
Cross-dataset transfer uses ScreenSpot-v2~\cite{osatlas}. We score the top-1
predictions of five grounders spanning three design families: attention-based
(GUI-Actor~\cite{guiactor}, GUI-AIMA~\cite{guiaima}), coordinate-generation
(UGround~\cite{uground}, OS-Atlas~\cite{osatlas}), and agent-integrated
(UI-TARS~\cite{uitars}), yielding $7{,}905$ pooled prediction--label pairs
($2{,}792$ correct, $5{,}113$ incorrect). The heterogeneity is deliberate: a
diagnosis drawn from one grounder could reflect that model's error distribution
rather than a property of the verifier. The base grounder for correction is
GUI-AIMA two-stage, the strongest single model at $61.54\%$ top-1 accuracy.

\textbf{Metrics.} AUROC measures threshold-free ranking of correct above incorrect predictions; $V_{\text{miss}}(\tau)$ measures rejection of wrong predictions, always paired with the false-rejection rate it costs. For
selective prediction we report the area under the risk--coverage curve (AURC)~\cite{geifman2017selective}, lower being better. Paired AUROC comparisons use DeLong's test~\cite{delong}, correction outcomes McNemar's test~\cite{mcnemar}, and intervals are $95\%$ bootstrap over $10{,}000$ resamples.

\begin{table*}[t]
\centering
\caption{Comparison of verification signals on ScreenSpot-Pro, held-out.
\new{AUROC on three sets: GUI-AIMA's $1{,}581$ predictions, $7{,}905$ predictions pooled over five grounders, and the $7{,}550$ probe candidates of \cref{ssec:diag_results} (--- = not computed).}
$V_{\text{miss}}$ at $\tau{=}0.5$\new{, pooled}; AURC \new{on GUI-AIMA's predictions,} lower is better; gain is over the
GUI-AIMA base ($61.54\%$).}
\label{tab:main}
\small
\setlength{\tabcolsep}{6pt}
\begin{tabular}{llcccccc}
\toprule
 & & \multicolumn{3}{c}{\new{AUROC $\uparrow$}} & & & \\
\cmidrule(lr){3-5}
Signal & Origin & \new{GUI-AIMA} & \new{Pooled} & \new{Probe} & $V_{\text{miss}}$ $\uparrow$
  & AURC $\downarrow$ & Gain $\uparrow$ \\
\midrule
Zoom-consistency~\cite{zoomconsistency}   & self-derived & 0.666 & \new{---} & \new{---} & --- & 0.268 & --- \\
\del{M53a}Cross-grounder agreement                   & external     & 0.765 & \new{---} & \new{---} & --- & --- & --- \\
InternVL2.5-8B zero-shot~\cite{internvl25} & external     & \new{---} & \new{---} & 0.643 & --- & --- & --- \\
Off-the-shelf verifier~\cite{guiactor}     & external     & 0.770 & \new{0.870} & \new{0.782} & \new{36.6} & \new{0.201} & --- \\
\midrule
\textbf{Ours (correctness-trained)}        & external
  & \new{\textbf{0.801}} & \textbf{0.904} & \new{\textbf{0.853}} & \textbf{86.1} & \new{\textbf{0.174}} & \textbf{+1.83} \\
\bottomrule
\end{tabular}
\end{table*}

\subsection{Ranking, Calibration, and Rejection Cost}
\label{ssec:e_main}

Pooled over five grounders, the correctness-trained verifier reaches $0.904$
held-out AUROC \new{against $0.870$ off the shelf}. \new{On GUI-AIMA's predictions it reaches $0.801$} against $0.770$ off the shelf ($95\%$ CI $[\new{0.746, 0.794}]$)\new{, a difference}
significant under DeLong's \new{paired} test ($p = 3.4{\times}10^{-5}$)\new{. On the probe candidates, InternVL~\cite{internvl25}, the off-the-shelf verifier, and ours reach $0.643$, $0.782$, and $0.853$}. Per-grounder AUROC
\new{ranges from $0.801$ to $0.942$} (\cref{tab:pergrounder}). The two halves of that table rank the grounders
identically: the grounder whose wrong predictions the baseline rejects least
often (GUI-AIMA, $13.5\%$) is also the one our verifier ranks least well
($0.801$), and the grounder with the highest native rejection (UI-TARS,
$53.8\%$) is ranked best ($0.942$). \del{M44} This is why the confident-error analysis of
\cref{ssec:e_confident} runs on GUI-AIMA: the hardest case in the pool rather
than a favourable one. Temperature scaling reduces ECE from $0.068$ to $0.047$,
and the target-type asymmetry survives training, with pooled AUROC of \new{$0.915$}
on text against $0.829$ on icons.

Rejection quality is uninformative without the false rejections it buys. Pooled
over the $2{,}792$ correct and $5{,}113$ wrong held-out predictions, the
off-the-shelf verifier rejects \new{$36.6\%$} of wrong predictions; ours rejects $86.1\%$ at $\tau = 0.5$ (false-rejection rate $22.1\%$, accept-accuracy
$75.4\%$) and $96.0\%$ at $\tau = 0.9$ ($46.1\%$, $88.0\%$). Both are usable operating points for different deployments, and \cref{ssec:e_confident}
characterizes the continuum between them. \new{Tab.~\ref{tab:cost} (supplement) compares verifiers at matched false-rejection rates.}

\subsection{Catching Confident Errors}
\label{ssec:e_confident}

\begin{figure*}[t]
\centering
\includegraphics[width=0.98\textwidth]{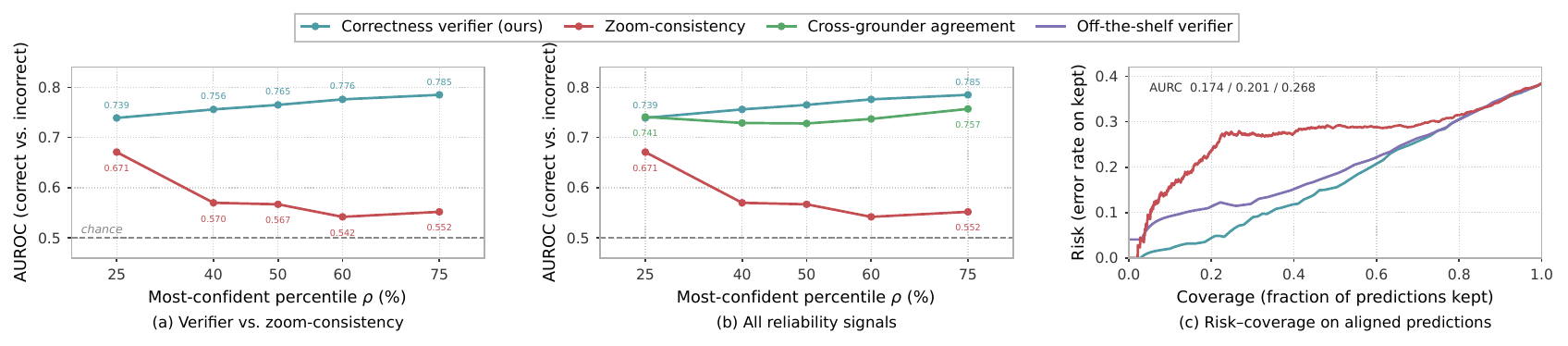}
\caption{Confident errors evade self-consistency but not an external verifier.
(a) Verifier vs.\ zoom-consistency on confident subsets. (b) All three signals.
(c) Risk--coverage on aligned predictions.}
\label{fig:confident}
\end{figure*}

A reliability signal is deployed to decide which predictions to act on, so its
value lies in its discriminative power among the predictions it recommends
acting on. \del{M45}
\Cref{sec:diagnosis} predicts that self-referential signals fail exactly this
test, and we measure it directly.
We rank GUI-AIMA's predictions by its stage-1 to stage-2 displacement, the published zoom-consistency signal~\cite{zoomconsistency}, retain the $\rho$
most confident, and compute each signal's AUROC within that subset.
\Cref{fig:confident}(a) shows the outcome. On the most-confident half, zoom-consistency falls to $0.567$ AUROC, barely above chance: within that subset nearly every prediction is stable under zooming, correct or not, so
conditioning on the signal has removed the variance that made it informative. The correctness verifier, whose scores are formed independently of the
selection criterion, retains $0.765$ and \new{stays between $0.739$ and $0.785$ across all cutoffs}.

\Cref{fig:confident}(b) adds cross-grounder agreement, which holds at
$0.728$--$0.757$ \new{and matches the verifier at $\rho{=}25\%$}. \del{M32} The supplementary material repeats the analysis with the partition defined by agreement instead\new{: agreement then falls to $0.496$ within its own most-confident quarter, while the verifier stays at or above $0.730$ under both partitions.}\del{M58}

This does not show self-consistency signals are
useless; at full coverage zoom-consistency carries real signal, and it remains
a usable if inferior abstention criterion (\cref{fig:confident}c). \new{Within the most-confident subsets, the signal used for selection retains little discriminative power, whereas the verifier, whose scores are formed independently of the selection, retains it under both partitions we tested.}

\subsection{Correction and Sensitivity}
\label{ssec:e_risk}

\Cref{tab:correction} reports correction over the GUI-AIMA base at the
pre-specified $0.9/0.9$ gate. Admitting one alternative from each remaining
grounder ($m{=}4$) yields $+1.64$ points (help $40$, hurt $14$,
$p = 5.4{\times}10^{-4}$); expanding the pool with each grounder's additional
scored candidates yields $+1.83$ (help $44$, hurt $15$,
$p = 2.0{\times}10^{-4}$), reaching $63.38\%$. Both use the identical gate, so
the increment is attributable to candidate coverage rather than to policy. \new{Under the same gate and pool, the off-the-shelf verifier loses $0.70$ points and an easy-negative control gains $0.13$ (Tab.~\ref{tab:cost}), so the gain comes from the retrained verifier, not the gate.} The help-to-hurt ratio near $3{:}1$ is the signature of the gate operating as
designed: by the argument of \cref{ssec:m_gate}, an unconditional re-ranker at
$\alpha = 0.615$ would expose more samples to breakage than to repair. The
gains are modest, and their ceiling is measurable: an oracle selecting the best
available candidate from the same pool would reach $72.1\%$, a $10.6$-point
headroom.\del{M35}
A policy with tuned thresholds can manufacture a gain, so we sweep every free parameter. Across $\tau \in [0.5, 0.95]$ the gain is positive and significant
everywhere, from $+1.33$ to $+1.96$, and our pre-specified $\tau = 0.9$ yields $+1.64$, below the sweep maximum of $+1.96$ at $\tau = 0.6$. Varying the two
thresholds independently gives the same picture: all twelve settings positive, the best again exceeding the point we report. Removing the displacement constraint entirely still yields $+1.39$, so $\delta = 0.02$ contributes
roughly $0.25$ points and the headline survives without it. The gain rises
monotonically with pool size ($+0.74$, $+1.16$, $+1.44$, $+1.64$ averaged over
all $\binom{4}{m}$ subsets) with increments shrinking from $+0.42$ to $+0.20$,
so additional candidates would not approach the oracle. We report the
conservative point because it was fixed before the test numbers were read, not because it is optimal. \new{Full sweeps are in the supplementary material.}
\begin{table}[t]
\centering
\caption{Correctness-gated correction (leakage-free) over the GUI-AIMA base at
$\tau_{\text{low}}{=}\tau_{\text{high}}{=}0.9$, $\delta{=}0.02$. help/hurt:
predictions corrected to right / broken to wrong.}
\label{tab:correction}
\footnotesize
\setlength{\tabcolsep}{3pt}
\begin{tabular}{@{}lrrrrr@{}}
\toprule
Candidate pool & Acc. & Gain & help & hurt & $p$ \\
\midrule
GUI-AIMA base & 61.54 & --- & --- & --- & --- \\
\midrule
Cross-grounder ($m{=}4$) & \new{63.19} & $+1.64$ & 40 & 14 & $5.4$e-4 \\
Expanded pool            & 63.38 & $+1.83$ & 44 & 15 & $2.0$e-4 \\
\midrule
Oracle selector          & 72.11 & \new{$+10.56$} & --- & --- & --- \\
\bottomrule
\end{tabular}
\end{table}

\subsection{Ablations and Transfer}
\label{ssec:e_ablation}

Retraining the verifier under the frozen recipe with three negative
compositions \new{(}stratified only, the full mixture minus secondary peaks, and
base plus secondary peaks only\new{)} moves held-out pooled AUROC by less than
$0.004$ ($0.9003$--$0.9038$). No single source is causally necessary: secondary
peaks require access to an attention map while cross-grounder confusions need
only a second model's output, so a practitioner may use whichever is cheapest
to mine. \new{The three compositions perform alike because each contains plausible-yet-wrong negatives: the subtle negatives of the stratified base set are the grounders' own near-misses. To separate the negatives from task adaptation, we trained an easy-negative control from the same checkpoint with the conventional negatives of~\cite{guiactor}, using the same folds, recipe, and $8{,}440$-pair budget. The control reaches $0.847$ pooled AUROC (off-the-shelf $0.870$), still accepts $62.7\%$ of secondary-peak candidates against $20.1\%$ for ours, and gains only $0.13$ points under the gate (Tab.~\ref{tab:cost}). The improvement therefore comes from the plausible-yet-wrong negatives rather than from adaptation to the benchmark.}

Transfer supports the same reading. Without retraining, the fold models score
grounder predictions on ScreenSpot-v2~\cite{osatlas} under an identical probe,
reaching $0.826$ pooled AUROC; because no ScreenSpot-v2 screenshot appears in
any training fold, that benchmark is held out by construction. \del{M46}
\section{Conclusion}
\label{sec:conclusion}

We audited the assumption that a learned verifier makes GUI grounding safe, and
found it fails in a specific way. Existing grounding verifiers judge
plausibility rather than correctness: they accept a grounder's own secondary
attention peaks at $84.3\%$, and reject fewer than half of all wrong
predictions for four of five grounders. A probe holding correctness fixed while
varying visual plausibility localizes the failure to near-identity, with the
acceptance margin falling from $15.2$ points on text elements to $0.9$ on
icons. The defect is installed by supervision and removed by it: \new{a matched control trained with conventional negatives retains the bias, while} the same 2B architecture retrained against
plausible-yet-wrong negatives \new{removes it and reaches} $0.904$ \new{pooled AUROC}. \new{Used as a correction gate}, that
judgment converts into $+1.83$ points without modifying the~grounder.

\new{Two limitations remain.} No signal we tested reliably detects confident
grounding errors, ours included at $0.765$, and correction saturates with
candidate coverage while a $10.6$-point oracle ceiling stands above the base.
The bottleneck is recognition, not generation. Our evidence rests on one
benchmark family, five grounders, and one verifier interface, and that UI-TARS
\new{rejects more than half of its wrong predictions} while the other four do not shows plausibility bias is a tendency
rather than a law. \del{M42}\del{M72}

\clearpage
{
    \small
    \bibliographystyle{ieeenat_fullname}
    \bibliography{References}
}

\clearpage
\appendix
\begin{center}
{\large\bfseries Supplementary Material}\\[2pt]
{\normalsize Confidently Wrong: Auditing Plausibility Bias in
GUI Grounding Verifiers}\\[4pt]
{\small\itshape \new{Table, figure, and equation numbers continue those of the main paper, and bracketed citations refer to its reference list.}}
\end{center}
\vspace{0.8em}

\section{Positioning}
\label{app:positioning}

\begin{figure}[h]
\centering
\includegraphics[width=\linewidth]{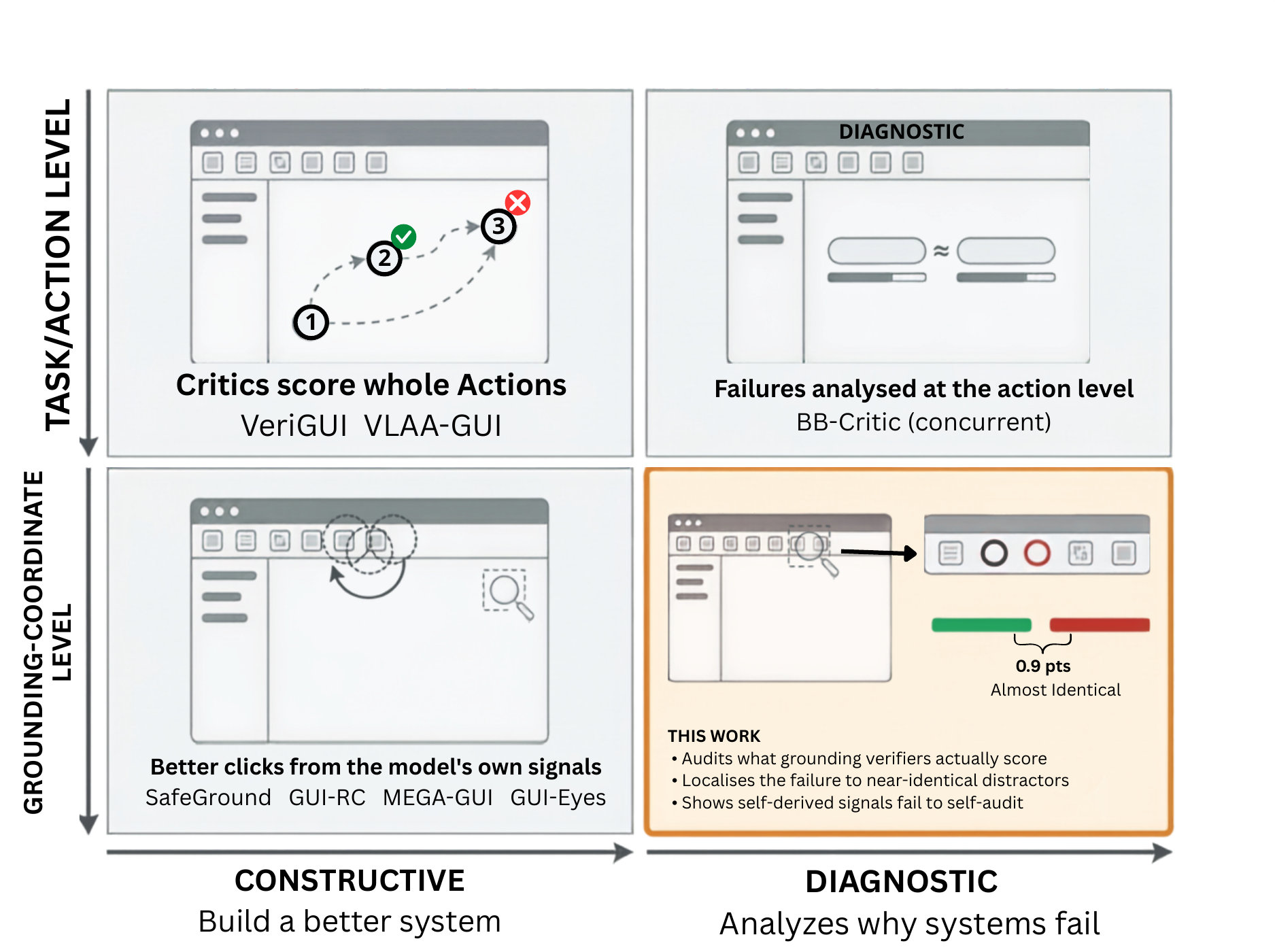}
\caption{Positioning against prior work on GUI reliability.}
\label{fig:positioning}
\end{figure}

\Cref{fig:positioning} situates this work against prior art on GUI
reliability. Almost all of that work is constructive: it proposes a stronger
grounder, a better verifier, or a recovery loop. The few diagnostic studies
target grounders or action-level critics. Our work occupies the remaining cell,
a quantitative diagnosis of grounding-coordinate verifiers with a correction
that follows from the diagnosis.

\section{Score Distributions by Target Type}
\label{app:margin}

\Cref{tab:acceptance} reports acceptance rates; the underlying score
distributions make the mechanism clearer. On text targets the correct
location's median score is $0.969$, close to saturation, while the grounder's
second choice sits at $0.707$, and the two interquartile ranges barely overlap.
On icons the correct target's median falls to $0.777$ while the wrong
candidate's moves only from $0.707$ to $0.680$, and the two boxes overlap
across most of their range. The collapse is therefore driven mainly by the
verifier losing confidence in correct icons rather than by gaining confidence
in wrong ones: the correct-target median drops $0.192$ while the secondary-peak
median drops $0.027$.

\begin{table}[h]
\centering
\caption{Off-the-shelf verifier score quantiles by candidate source and target
type. The correct/wrong median gap falls from $0.262$ on text to $0.097$ on
icons.}
\label{tab:deciles}
\small
\setlength{\tabcolsep}{3pt}
\begin{tabular}{@{}llrrrrrr@{}}
\toprule
Type & Source & $n$ & $p_{10}$ & $p_{25}$ & med & $p_{75}$ & $p_{90}$ \\
\midrule
\multirow{3}{*}{Text}
 & Ground truth   & 977 & 0.680 & 0.879 & \textbf{0.969} & 0.992 & 0.996 \\
 & Secondary peak & 254 & 0.408 & 0.562 & \textbf{0.707} & 0.867 & 0.956 \\
 & gap            &     &       &       & 0.262          &       &       \\
\midrule
\multirow{3}{*}{Icon}
 & Ground truth   & 604 & 0.469 & 0.621 & \textbf{0.777} & 0.914 & 0.969 \\
 & Secondary peak & 269 & 0.438 & 0.562 & \textbf{0.680} & 0.797 & 0.908 \\
 & gap            &     &       &       & 0.097          &       &       \\
\bottomrule
\end{tabular}
\end{table}

\begin{figure}[h]
\centering
\includegraphics[width=\linewidth]{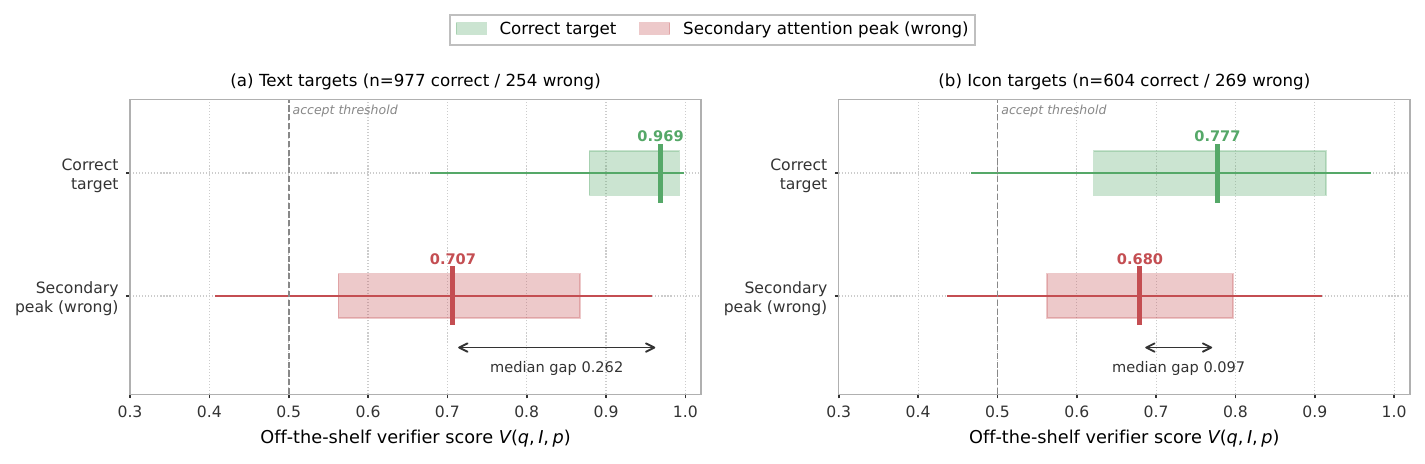}
\caption{Score distributions by target type. Median, interquartile range, and
$10$--$90$ percentile range.}
\label{fig:margin}
\end{figure}

\section{Target-Type Breakdown per Grounder}
\label{app:uitype}

\Cref{tab:uitype_grounder} splits both metrics by target type for each
grounder. Two patterns are worth noting. First, $V_{\text{miss}}$ is higher on
icons than on text for every one of the five grounders: the off-the-shelf
verifier rejects wrong icon clicks slightly more often. This rules out ``icons
are simply harder'' as an explanation for the margin collapse of
\cref{tab:acceptance}, which is specific to the comparison against the
grounder's own second choice. Second, our correctness-trained verifier shows a
text/icon AUROC gap for every grounder, from \new{$0.033$ to $0.159$}, pooling to
\new{$0.915$} against $0.829$. Correctness training narrows the gap but does not
close it.

\begin{table}[h]
\centering
\caption{Target-type breakdown per grounder. Left: $V_{\text{miss}}(0.5)$ for
the off-the-shelf verifier. Right: held-out AUROC for our verifier.}
\label{tab:uitype_grounder}
\small
\setlength{\tabcolsep}{4pt}
\begin{tabular}{@{}lrrr@{\hskip 8pt}rrr@{}}
\toprule
& \multicolumn{3}{c}{$V_{\text{miss}}$ (\%)}
& \multicolumn{3}{c}{AUROC (ours)} \\
\cmidrule(lr){2-4}\cmidrule(lr){5-7}
Grounder & Text & Icon & $\Delta$ & Text & Icon & $\Delta$ \\
\midrule
GUI-Actor & 16.2 & 25.3 & $+9.1$ & 0.878 & \new{0.732} & $-0.146$ \\
GUI-AIMA  & 11.9 & 15.0 & $+3.1$ & \new{0.847} & 0.688 & \new{$-0.159$} \\
UGround   & 38.3 & 38.7 & $+0.4$ & 0.912 & \new{0.879} & \new{$-0.033$} \\
OS-Atlas  & 39.1 & 41.9 & $+2.8$ & 0.932 & \new{0.793} & \new{$-0.139$} \\
UI-TARS   & 52.5 & 55.5 & $+3.0$ & 0.948 & \new{0.878} & \new{$-0.070$} \\
\midrule
Pooled    & 35.5 & 37.6 & $+2.1$ & \new{0.915} & 0.829 & \new{$-0.086$} \\
\bottomrule
\end{tabular}
\end{table}

\section{Per-Domain Acceptance by Candidate Source}
\label{app:domainsource}

\Cref{tab:domainsource} extends \cref{tab:acceptance} across the six domains.
The plausibility gradient holds in five of six. Office is the exception:
neighbour perturbations are accepted at $75.8\%$ there, above cross-grounder
confusions at $64.7\%$, inverting the ordering. That subset is small
($n{=}33$), so the interval is wide, but a plausible mechanism is that Office
ribbons place near-identical controls immediately adjacent, making a small
displacement land on a genuinely similar element.

\begin{table}[h]
\centering
\caption{Off-the-shelf acceptance rate (\%) by candidate source and domain,
with sample counts.}
\label{tab:domainsource}
\small
\setlength{\tabcolsep}{3pt}
\begin{tabular}{@{}lrrrr@{}}
\toprule
Domain & Ground truth & Sec.\ peak & Cross-gr. & Neighbour \\
\midrule
CAD        & 96.2 \tiny(261) & 87.9 \tiny(116) & 62.3 \tiny(1006) & 52.1 \tiny(71) \\
Creative   & 88.6 \tiny(341) & 81.8 \tiny(154) & 66.7 \tiny(1117) & 52.6 \tiny(95) \\
Dev        & 93.6 \tiny(299) & 80.0 \tiny(90)  & 61.4 \tiny(988)  & 45.5 \tiny(55) \\
OS         & 95.4 \tiny(196) & 84.0 \tiny(50)  & 58.0 \tiny(674)  & 38.9 \tiny(36) \\
Office     & 95.2 \tiny(230) & 89.8 \tiny(49)  & 64.7 \tiny(584)  & 75.8 \tiny(33) \\
Scientific & 93.3 \tiny(254) & 85.9 \tiny(64)  & 66.7 \tiny(744)  & 53.5 \tiny(43) \\
\midrule
All        & 93.4 \tiny(1581) & 84.3 \tiny(523) & 63.4 \tiny(5113) & 52.3 \tiny(333) \\
\bottomrule
\end{tabular}
\end{table}

\section{Per-Domain Results, Plotted}
\label{app:perdomain}

\begin{figure*}[h]
\centering
\includegraphics[width=0.92\textwidth]{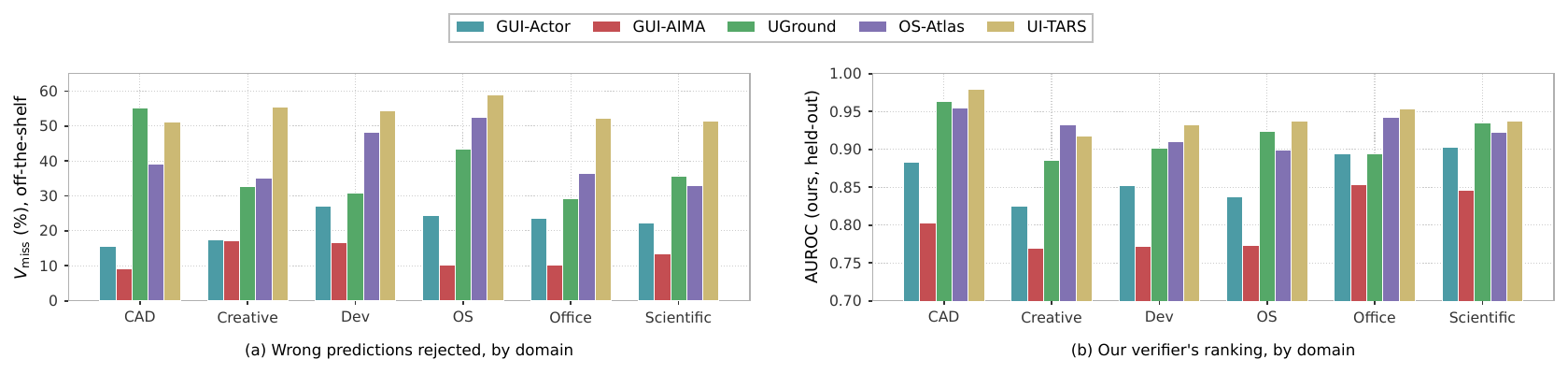}
\caption{Per-domain verification on ScreenSpot-Pro. (a) $V_{\text{miss}}(0.5)$
for the off-the-shelf verifier. (b) Held-out AUROC of our verifier.}
\label{fig:perdomain}
\end{figure*}

\Cref{fig:perdomain} plots the data of \cref{tab:pergrounder}. The two panels
make the family ordering visible at a glance: the two attention-based grounders
form the lowest pair of bars in every domain of panel (a) and again in
panel (b).

\section{Negative Generation and Training Composition}
\label{app:alg}

\Cref{alg:generator} states the generation and filtering procedure of
\cref{ssec:m_negatives} in full, and \cref{tab:trainmix} reports the resulting
composition. The filtering block is the part driven by the diagnosis: neighbour
perturbations are discarded because the off-the-shelf verifier already rejects
\new{about half of them}, and cross-grounder negatives are subsampled to balance
against positives.

\begin{algorithm}[h]
\caption{Plausibility-Adversarial Generation and Filtering}
\label{alg:generator}
\begin{algorithmic}[1]
\Require grounders $\mathcal{G}$; samples $\mathcal{D}$ with screenshot $I$,
instruction $q$, ground-truth box $B$
\Ensure labelled training pool $\mathcal{E}$
\State $\mathcal{E} \gets \varnothing$
\ForAll{$(I,q,B) \in \mathcal{D}$}
  \State add $(I,q,\textsc{Center}(B),\, y{=}1,\, \textsc{gt\_center})$
         to $\mathcal{E}$
  \ForAll{\new{peak $p_{\text{sec}}$ of rank 2 or 3 in GUI-AIMA's attention map}}
    \If{$p_{\text{sec}} \notin B$}
      \State add $(I,q,p_{\text{sec}},\, y{=}0,\, \textsc{secondary\_peak})$
             to $\mathcal{E}$
    \EndIf
  \EndFor
  \State $p_{\text{nbr}} \gets$ \new{$\textsc{Center}(B) + 0.6\,(p_2 - \textsc{Center}(B))$, with $p_2$ GUI-AIMA's second peak}
  \If{\new{$p_{\text{nbr}} \notin B$}}
    \State add $(I,q,p_{\text{nbr}},\, y{=}0,\, \textsc{neighbor\_perturb})$
           to $\mathcal{E}$
  \EndIf
  \ForAll{\new{grounder $g_j \in \mathcal{G}$} whose top-1 $p_j \notin B$}
    \State add $(I,q,p_j,\, y{=}0,\, \textsc{cross\_grounder})$
           to $\mathcal{E}$
  \EndFor
\EndFor
\Statex \textbf{Diagnosis-driven filtering:}
\State discard all \textsc{neighbor\_perturb}
       \Comment{$52.3\%$ acceptance\new{: about half already rejected}}
\State subsample \textsc{cross\_grounder}: $5{,}113 \rightarrow 1{,}096$
\State retain \textsc{gt\_center} ($1{,}460$) and
       \textsc{secondary\_peak} ($364$)
\State \Return $\mathcal{E}$
\end{algorithmic}
\end{algorithm}

\begin{table}[h]
\centering
\caption{Training composition. Of ${\sim}7{,}550$ generated candidates,
$2{,}920$ enter the final mixture alongside a stratified base set.}
\label{tab:trainmix}
\small
\setlength{\tabcolsep}{4pt}
\begin{tabular}{@{}llr@{}}
\toprule
Component & Breakdown & Count \\
\midrule
Stratified base & 1{,}969 pos / 1{,}116 subtle / 2{,}435 empty & 5{,}520 \\
\midrule
Generated pos. & ground-truth centre & 1{,}460 \\
Generated neg. & cross-grounder 1{,}096 $+$ sec.\ peak 364 & 1{,}460 \\
\midrule
\textbf{Total} & & \textbf{8{,}440} \\
\bottomrule
\end{tabular}
\end{table}

\section{Rejection Operating Points}
\label{app:frr}

\Cref{tab:frr} tabulates the two operating points discussed in
\cref{ssec:e_main}. Rejecting more wrong predictions necessarily rejects more
correct ones, so the operating point is a deployment choice rather than a free
parameter.

\begin{table}[h]
\centering
\caption{Rejection quality and its cost, held-out and pooled over all five
grounders ($2{,}792$ correct, $5{,}113$ wrong). The off-the-shelf verifier
rejects \new{$36.6\%$} of wrong predictions at its native threshold.}
\label{tab:frr}
\small
\setlength{\tabcolsep}{5pt}
\begin{tabular}{@{}lrrr@{}}
\toprule
$\tau$ & Wrong rejected & False-rejection rate & Accept-accuracy \\
\midrule
$0.5$ & $86.1\%$ & $22.1\%$ & $75.4\%$ \\
$0.9$ & $96.0\%$ & $46.1\%$ & $88.0\%$ \\
\bottomrule
\end{tabular}
\end{table}

\section{Additional Reliability Signals}
\label{app:signals}

\Cref{tab:signals_full} gives the full numbers behind \cref{fig:confident} at
every cutoff, including a sampling-dispersion signal.

Following the family SafeGround belongs to~\cite{safeground}, we sample a
grounder $K{=}10$ times at temperature $1.0$ and take the spatial dispersion of
the resulting predictions as a confidence signal. This requires a stochastic
coordinate-output grounder; our attention-based base model is deterministic, so
the signal cannot be computed on the same pipeline as the other three columns.
We report it on UGround against UGround's own correctness labels, where it
\new{reaches $0.680$--$0.781$ across cutoffs. Our verifier on the same predictions reaches $0.891$ at $\rho{=}50\%$, against $0.730$ for dispersion.} We include
this for completeness and do not claim it as a comparison on equal footing.

\begin{table}[h]
\centering
\caption{Reliability signals on confident subsets of GUI-AIMA's predictions,
ranked by zoom-consistency. The dispersion column is measured on a different
grounder \new{(subsets ranked by dispersion)} and is not directly comparable to the other three.}
\label{tab:signals_full}
\small
\setlength{\tabcolsep}{4pt}
\begin{tabular}{@{}rrrrrr@{}}
\toprule
$\rho$ & $n$ & Zoom-cons. & Agreement & Verifier & Dispersion$^\dagger$ \\
\midrule
25\%  &  395 & 0.671 & \new{\textbf{0.741}} & \new{0.739} & \new{0.680} \\
40\%  &  632 & 0.570 & 0.729 & \new{\textbf{0.756}} & \new{0.710} \\
50\%  &  790 & 0.567 & 0.728 & \textbf{0.765} & \new{0.730} \\
60\%  &  948 & 0.542 & 0.737 & \new{\textbf{0.776}} & \new{0.755} \\
75\%  & 1185 & 0.552 & 0.757 & \new{\textbf{0.785}} & \new{0.781} \\
\midrule
100\% & 1581 & 0.666 & 0.765 & \textbf{0.801} & \new{0.818} \\
\bottomrule
\end{tabular}

\vspace{2pt}
{\footnotesize $^\dagger$ UGround, $K{=}10$ samples at $T{=}1.0$, scored
against UGround's own labels.}
\end{table}

\section{Cross-Partition Analysis}
\label{app:crosspartition}

The analysis of \cref{ssec:e_confident} partitions predictions by
zoom-consistency and then evaluates zoom-consistency within that partition. A
signal used to define a subset necessarily has restricted variance inside it,
so part of its measured collapse is attributable to range restriction rather
than to a failure of the signal itself. We therefore repeat the analysis with
the partition defined by cross-grounder agreement instead, evaluating all three
signals on both sets of subsets.

\new{The two self-derived signals do not behave alike. Agreement falls to $0.496$ at $\rho{=}25\%$ and $0.578$ at $\rho{=}50\%$ under its own partition, but holds at $0.728$ at $\rho{=}50\%$ under zoom-consistency's. Zoom-consistency is low under both partitions at $\rho{=}50\%$ ($0.567$ under its own and $0.573$ under agreement's), so its loss within confident subsets is not explained by range restriction alone. The correctness verifier is the only signal that holds under both partitions, never falling below $0.730$; at $\rho{=}25\%$ of the zoom-consistency partition it is matched by agreement ($0.739$ against $0.741$).} \new{Conditioning on a signal can remove much of the variance that made it informative, as it does for agreement here; we read these results as measurements on two signals, not as a general impossibility result.}

\begin{table}[h]
\centering
\caption{Cross-partition analysis. AUROC within the most-confident fraction
$\rho$, under two partition criteria. An asterisk marks the signal used to
define the partition. \new{Subsets are formed as in \cref{tab:signals_full}, so the upper block repeats its values.}}
\label{tab:crosspartition}
\small
\setlength{\tabcolsep}{5pt}
\begin{tabular}{@{}llrrr@{}}
\toprule
& $\rho$ & Zoom-cons. & Agreement & Verifier \\
\midrule
\multirow{5}{*}{\rotatebox{90}{\shortstack[c]{by zoom-\\consistency}}}
 & 25\%  & \new{0.671*} & \new{\textbf{0.741}} & \new{0.739} \\
 & 40\%  & \new{0.570*} & \new{0.729} & \textbf{0.756} \\
 & 50\%  & \new{0.567*} & 0.728 & \textbf{0.765} \\
 & 75\%  & \new{0.552*} & 0.757 & \textbf{0.785} \\
 & 100\% & 0.666* & 0.765 & \textbf{0.801} \\
\midrule
\multirow{5}{*}{\rotatebox{90}{\shortstack[c]{by\\agreement}}}
 & 25\%  & 0.571 & \new{0.496*} & \new{\textbf{0.730}} \\
 & 40\%  & 0.561 & \new{0.544*} & \new{\textbf{0.762}} \\
 & 50\%  & \new{0.573} & \new{0.578*} & \new{\textbf{0.771}} \\
 & 75\%  & \new{0.677} & \new{0.742*} & \new{\textbf{0.812}} \\
 & 100\% & 0.666 & 0.765* & \textbf{0.801} \\
\bottomrule
\end{tabular}
\end{table}

\section{Full Parameter Sweeps}
\label{app:sweeps}

\begin{figure*}[h]
\centering
\includegraphics[width=0.92\textwidth]{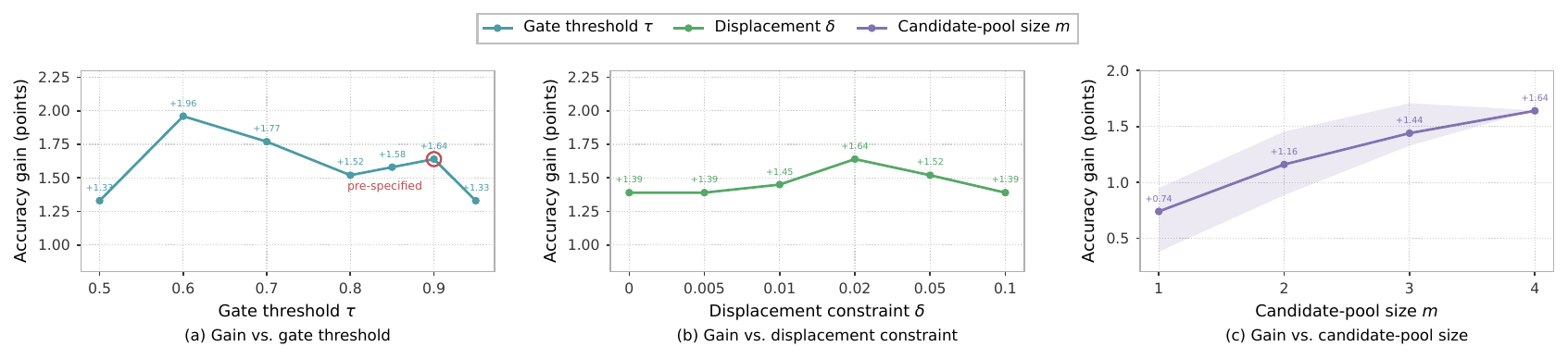}
\caption{Sensitivity of correctness-gated correction. (a) Gate threshold
$\tau$; the pre-specified point is circled. (b) Displacement constraint
$\delta$. (c) Candidate-pool size $m$.}
\label{fig:sensitivity}
\end{figure*}

\Cref{fig:sensitivity} plots the sweeps summarized in \cref{ssec:e_risk}, and
\cref{tab:sweep_tau,tab:sweep_delta,tab:sweep_pool,tab:sweep_asym} give the
exact values with help/hurt counts and $p$-values. Every one of the twenty-five
configurations tested yields a positive \new{gain, significant at the $0.05$ level in all but one ($\tau_{\text{low}}{=}0.9$, $\tau_{\text{high}}{=}0.7$: $+1.27$, $p{=}0.067$),} and
the pre-specified operating point, shaded in each table, is \new{not the maximum of the threshold sweeps; in the displacement sweep it is the maximum.}

\begin{table}[h]
\centering
\caption{Gate threshold sweep ($\delta{=}0.02$, $m{=}4$).}
\label{tab:sweep_tau}
\small
\setlength{\tabcolsep}{5pt}
\begin{tabular}{@{}lrrrr@{}}
\toprule
& Gain & help & hurt & $p$ \\
\midrule
$\tau = 0.50$ & $+1.33$ & 51 & 30 & $2.6{\times}10^{-2}$ \\
$\tau = 0.60$ & $+1.96$ & 59 & 28 & $1.2{\times}10^{-3}$ \\
$\tau = 0.70$ & $+1.77$ & 56 & 28 & $3.0{\times}10^{-3}$ \\
$\tau = 0.80$ & $+1.52$ & 42 & 18 & $2.7{\times}10^{-3}$ \\
$\tau = 0.85$ & $+1.58$ & 41 & 16 & $1.3{\times}10^{-3}$ \\
\rowcolor{gray!12}
$\tau = 0.90$ & $+1.64$ & 40 & 14 & $5.4{\times}10^{-4}$ \\
$\tau = 0.95$ & $+1.33$ & 30 &  9 & $1.1{\times}10^{-3}$ \\
\bottomrule
\end{tabular}
\end{table}

\begin{table}[h]
\centering
\caption{Displacement constraint sweep ($\tau{=}0.9$, $m{=}4$).}
\label{tab:sweep_delta}
\small
\setlength{\tabcolsep}{5pt}
\begin{tabular}{@{}lrrrr@{}}
\toprule
& Gain & help & hurt & $p$ \\
\midrule
$\delta = 0$      & $+1.39$ & 41 & 19 & $6.2{\times}10^{-3}$ \\
$\delta = 0.005$  & $+1.39$ & 41 & 19 & $6.2{\times}10^{-3}$ \\
$\delta = 0.01$   & $+1.45$ & 40 & 17 & $3.2{\times}10^{-3}$ \\
\rowcolor{gray!12}
$\delta = 0.02$   & $+1.64$ & 40 & 14 & $5.4{\times}10^{-4}$ \\
$\delta = 0.05$   & $+1.52$ & 37 & 13 & $9.4{\times}10^{-4}$ \\
$\delta = 0.10$   & $+1.39$ & 32 & 10 & $9.4{\times}10^{-4}$ \\
\bottomrule
\end{tabular}
\end{table}

\begin{table}[h]
\centering
\caption{Candidate-pool size. Mean gain over all $\binom{4}{m}$ subsets of the
four alternative grounders, at the fixed pre-specified gate.}
\label{tab:sweep_pool}
\small
\setlength{\tabcolsep}{6pt}
\begin{tabular}{@{}crrr@{}}
\toprule
$m$ & Mean gain & Min & Max \\
\midrule
1 & $+0.74$ & $+0.38$ & $+0.95$ \\
2 & $+1.16$ & $+0.89$ & $+1.45$ \\
3 & $+1.44$ & $+1.33$ & $+1.71$ \\
\rowcolor{gray!12}
4 & $+1.64$ & $+1.64$ & $+1.64$ \\
\bottomrule
\end{tabular}
\end{table}

\begin{table}[h]
\centering
\caption{Asymmetric gate. Gain in points as the two thresholds vary
independently ($\delta{=}0.02$, $m{=}4$).}
\label{tab:sweep_asym}
\small
\setlength{\tabcolsep}{6pt}
\begin{tabular}{@{}lrrrr@{}}
\toprule
& \multicolumn{4}{c}{$\tau_{\text{high}}$} \\
\cmidrule(lr){2-5}
$\tau_{\text{low}}$ & $0.70$ & $0.80$ & $0.90$ & $0.95$ \\
\midrule
$0.50$ & $+1.45$ & $+1.52$ & $+1.71$ & $+1.27$ \\
$0.70$ & $+1.77$ & $+1.77$ & $\mathbf{+1.83}$ & $+1.45$ \\
$0.90$ & $+1.27$ & $+1.45$ & \cellcolor{gray!12}$+1.64$ & $+1.33$ \\
\bottomrule
\end{tabular}
\end{table}

\section{Negative-Source Ablation}
\label{app:ablation}

\Cref{tab:ablation} gives the exact values behind the range quoted in
\cref{ssec:e_ablation}. Each variant retrains the verifier under the frozen
recipe of \cref{ssec:m_training} with a different negative composition, so the
backbone, initialization, and every optimization hyperparameter are identical
across rows and the differences are attributable to the negatives alone.

The spread is below $0.004$ and the ordering is not stable across confident
subsets. The interpretation we take is bounded: all three retrained
compositions contain plausible-yet-wrong negatives, so the experiment varies
the mixture within that class rather than testing its necessity. \new{The degenerate
case, negatives that are wrong but implausible, is represented by the off-the-shelf verifier ($0.870$ pooled) and is trained directly by the easy-negative control of \cref{app:cost} ($0.847$), which retains the bias.} What the ablation
licenses is therefore that the correctness objective, instantiated with any
reasonable adversarial mixture, removes the bias; it does not license the
stronger claim that negative composition never matters at any scale.

\begin{table}[h]
\centering
\caption{Negative-source ablation, held-out pooled AUROC. \new{The two upper rows use conventional negatives (the degenerate composition); the rows below retrain with plausible-yet-wrong negatives. On GUI-AIMA's predictions alone, the off-the-shelf verifier reaches $0.770$ and the control $0.746$.}\del{S2}}
\label{tab:ablation}
\small
\setlength{\tabcolsep}{6pt}
\begin{tabular}{@{}lc@{}}
\toprule
Negative composition & Pooled AUROC \\
\midrule
Off-the-shelf (coarse negatives) & \new{0.870} \\
\new{Easy-negative control (\cref{app:cost})} & \new{0.847} \\
\midrule
Stratified only (no adversarial) & 0.9035 \\
No secondary-peak negatives      & 0.9003 \\
Base $+$ secondary-peak only     & 0.9038 \\
\midrule
Full mixture (main model)        & \textbf{0.904} \\
\bottomrule
\end{tabular}
\end{table}

\section{\new{Easy-Negative Control and Matched-Cost Comparison}}
\label{app:cost}
\new{The easy-negative control continues training the released verifier checkpoint with the conventional negatives of~\cite{guiactor} (a point on a different element or a random point outside the target), using the same five folds, frozen recipe, and $8{,}440$-pair budget as our verifier; only the negatives differ. \Cref{tab:cost} scores the three verifiers under the identical probe. At a false-rejection rate (FRR) of $10\%$ the control and our verifier reject a similar share of wrong predictions ($69.3\%$ and $71.4\%$); the difference appears at higher FRR and on the plausible candidates, where the control still accepts $62.7\%$ of secondary peaks and ours $20.1\%$.}

\begin{table}[h]
\centering
\caption{\new{Easy-negative control and matched-cost comparison under the identical probe. $V_{\text{miss}}$, FRR, and acceptance in \%, pooled over five grounders. Intervals are $95\%$ bootstrap over screenshots ($10{,}000$ resamples). $V_{\text{miss}}$ at a matched FRR is read from each verifier's ROC curve by linear interpolation. The correction gain uses the gate of \cref{eq:gate} with $m{=}4$.}}
\label{tab:cost}
\footnotesize
\setlength{\tabcolsep}{2pt}
\begin{tabular}{@{}lccc@{}}
\toprule
\new{} & \new{Off-the-shelf} & \new{Control} & \new{Ours} \\
\midrule
\new{AUROC (pooled)} & \new{0.870} & \new{0.847} & \new{0.904} \\
\new{\quad $95\%$ interval} & \new{$[0.859, 0.880]$} & \new{$[0.837, 0.856]$} & \new{$[0.895, 0.912]$} \\
\new{AUROC (GUI-AIMA)} & \new{0.770} & \new{0.746} & \new{0.801} \\
\new{AUROC (probe)} & \new{0.782} & \new{0.781} & \new{0.853} \\
\new{$V_{\text{miss}}$ / FRR at $\tau{=}0.5$} & \new{36.6 / 2.6} & \new{52.4 / 4.0} & \new{86.1 / 22.1} \\
\new{$V_{\text{miss}}$ at FRR $= 10\%$} & \new{64.7} & \new{69.3} & \new{71.4} \\
\new{$V_{\text{miss}}$ at FRR $= 22.1\%$} & \new{80.6} & \new{80.0} & \new{86.1} \\
\new{Secondary-peak accept. $\downarrow$} & \new{84.3} & \new{62.7} & \new{20.1} \\
\new{All-wrong accept. $\downarrow$} & \new{64.7} & \new{48.3} & \new{14.1} \\
\new{Correction gain (pts)} & \new{$-0.70$} & \new{$+0.13$} & \new{$+1.64$} \\
\bottomrule
\end{tabular}
\end{table}

\section{\new{Probe Covariates}}
\label{app:covariates}
\new{Candidate sources can differ in distance to the target, target size, and visual similarity as well as in plausibility. \Cref{tab:covariates} reports acceptance by the off-the-shelf verifier within terciles of distance from the candidate to the centre of the ground-truth box (normalized coordinates; terciles over all $5{,}969$ wrong candidates). Neighbour perturbations are closest to the target yet accepted least, and secondary peaks are accepted most in every tercile. Within terciles of visual-encoder similarity between the candidate and target crops (features of the verifier's Qwen2-VL vision tower; one candidate per source and sample, $2{,}145$ in total), secondary peaks are accepted at $75$--$92\%$ and cross-grounder confusions at $49$--$73\%$. Icon targets are $4.8\times$ smaller than text targets in median box area, and secondary-peak acceptance stays between $84\%$ and $89\%$ across icon size terciles.}

\begin{table}[h]
\centering
\caption{\new{Off-the-shelf acceptance (\%) by candidate source within distance terciles T1--T3 (closest first).}}
\label{tab:covariates}
\footnotesize
\setlength{\tabcolsep}{4pt}
\begin{tabular}{@{}lrccc@{}}
\toprule
\new{Source} & \new{$n$} & \new{Median distance} & \new{T1 / T2 / T3} & \new{All} \\
\midrule
\new{Secondary peak} & \new{523} & \new{0.129} & \new{91 / 81 / 82} & \new{84.3} \\
\new{Cross-grounder} & \new{5{,}113} & \new{0.152} & \new{77 / 54 / 59} & \new{63.4} \\
\new{Neighbour} & \new{333} & \new{0.087} & \new{81 / 32 / 24} & \new{52.3} \\
\bottomrule
\end{tabular}
\end{table}

\section{\new{Paired Text and Icon Comparison}}
\label{app:paired}
\new{The margins of \cref{tab:acceptance} compare all ground-truth targets ($977$ text, $604$ icon) with all secondary peaks ($254$ text, $269$ icon), which are different sets of samples. \Cref{tab:paired} pairs each secondary-peak candidate with the ground-truth target of the same sample, so both terms of each margin come from the same instances ($178$ text and $186$ icon samples; a sample can contribute two secondary peaks, the second- and third-ranked peaks of GUI-AIMA's attention map). The paired margin is $13.8$ points on text and $0.0$ on icons; their difference is $13.8$ points ($95\%$ CI $[5.3, 22.6]$, one-sided bootstrap $p = 0.001$, $10{,}000$ resamples over samples). To control for size, the pairs are split into terciles of ground-truth box area, computed over text and icon pairs together. Text exceeds icon in every tercile, although icons dominate the smallest tercile and text the largest, so the outer terciles hold few pairs of the minority type.}

\begin{table}[h]
\centering
\caption{\new{Paired off-the-shelf acceptance margin (\%), ground-truth target minus secondary peak of the same sample, by target type and target-size tercile (T1 smallest). Pair counts in parentheses.}}
\label{tab:paired}
\footnotesize
\setlength{\tabcolsep}{4pt}
\begin{tabular}{@{}lccc@{}}
\toprule
\new{Pairs} & \new{Text margin} & \new{Icon margin} & \new{Difference} \\
\midrule
\new{T1 (smallest)} & \new{6.5 (31)} & \new{2.8 (143)} & \new{3.7} \\
\new{T2} & \new{17.2 (64)} & \new{$-4.6$ (109)} & \new{21.8} \\
\new{T3 (largest)} & \new{13.8 (159)} & \new{5.9 (17)} & \new{7.9} \\
\midrule
\new{All pairs} & \new{13.8 (254)} & \new{0.0 (269)} & \new{13.8} \\
\bottomrule
\end{tabular}
\end{table}

\section{Grounder Failure Correlation}
\label{app:disjointness}

Correction is only possible if grounders fail on different samples, so the
$10.6$-point oracle headroom of \cref{tab:correction} depends on how much their
errors overlap. We quantify this with two association measures over the
$1{,}581$ paired correctness outcomes: the $\phi$ coefficient, and lift, the
ratio of observed joint failure probability to the product of marginal failure
rates. Lift corrects for the fact that two weak grounders fail together often
simply because both fail often.

\Cref{tab:disjointness} reports both for all ten pairs. Averaged by
architectural family, mean lift is $1.292$ within family against $1.186$ across
it, and mean $\phi$ is $0.446$ against $0.362$. Both statistics point the same way: grounders of the same family fail together somewhat more often. With two
within-family and eight cross-family pairs the comparison has little power, so we state this as a descriptive observation rather than a tested claim. All ten
pairs show lift above $1.0$, so failures are positively correlated but far from identical, and that residual disagreement is what the oracle headroom measures.

\begin{table}[h]
\centering
\caption{Pairwise failure association on ScreenSpot-Pro ($n{=}1{,}581$).
``Same'' denotes a pair drawn from one architectural family; UI-TARS is
classified as agent-integrated.}
\label{tab:disjointness}
\small
\setlength{\tabcolsep}{6pt}
\begin{tabular}{@{}llcc@{}}
\toprule
Pair & Family & $\phi$ & Lift \\
\midrule
GUI-Actor / GUI-AIMA & same & 0.389 & 1.414 \\
UGround / OS-Atlas   & same & 0.503 & 1.171 \\
\midrule
GUI-Actor / UGround  & diff & 0.518 & 1.301 \\
GUI-Actor / OS-Atlas & diff & 0.411 & 1.170 \\
GUI-Actor / UI-TARS  & diff & 0.394 & 1.175 \\
GUI-AIMA / UGround   & diff & 0.335 & 1.293 \\
GUI-AIMA / OS-Atlas  & diff & 0.248 & 1.154 \\
GUI-AIMA / UI-TARS   & diff & 0.220 & 1.148 \\
UGround / UI-TARS    & diff & 0.432 & 1.158 \\
OS-Atlas / UI-TARS   & diff & 0.338 & 1.088 \\
\midrule
Mean, same family    &      & 0.446 & 1.292 \\
Mean, cross family   &      & 0.362 & 1.186 \\
\bottomrule
\end{tabular}
\end{table}

\section{Compute Cost}
\label{app:compute}

Verification adds one forward pass of a 2B model per candidate, roughly $0.3$\,s per prediction in our setting. The gate is cheaper than that figure suggests: the veto of \cref{eq:gate} resolves the majority of samples after a
single pass on $p_0$, and the $m$ additional passes are incurred only where the base is doubted. This compares favourably with sampling-based signals, which
require $K$ grounder passes regardless of
outcome~\cite{safeground, guirc}. Latency-critical deployments may reserve verification for the low-confidence tail identified by the risk--coverage analysis of \cref{ssec:e_confident}.

Training cost is one fine-tuning run of a 2B model on $8{,}440$ examples for
three epochs with the vision encoder frozen, under two GPU-hours on a single RTX 6000 Ada. \new{Every trained model in the paper (five fold models each for our verifier, the three ablation compositions, and the easy-negative control of \cref{tab:ablation}; $25$ runs) uses the same recipe, so reproducing all of them costs under fifty GPU-hours.}
\section{Reproducibility}
\label{app:repro}

\new{We release the code and data at \url{https://github.com/Rashid0002/confidently-wrong}: the five grounders' predictions, the fold assignment, the probe candidates, the held-out scores of every verifier on every prediction and probe candidate, and the scripts that produced them. A single script regenerates every table and every number in the text from the released files, without retraining and without a GPU, and checks each against the value printed in the paper; a second script redraws the data figures. All AUROC values count tied scores as one half, since the verifier outputs bfloat16 probabilities and ties are frequent. The ScreenSpot-v2 transfer scores and the training mixture of \cref{tab:trainmix} are not part of the release.}

Two components are not redistributed. ScreenSpot-Pro images are available from
the benchmark's official release~\cite{screenspotpro}, and the verifier
initializes from the public GUI-Actor verifier checkpoint~\cite{guiactor}; both
are third-party artifacts we do not own. The scripts that require them are
marked as such, and the results they produce are already included as scored
outputs.
\section{Scope Notes}
\label{app:scope}

\textbf{Dispersion-based signals.} These require a stochastic
coordinate-output grounder~\cite{safeground}. Our attention-based base model is
deterministic, so the comparison in \cref{tab:signals_full} is run on a
different grounder against its own labels and is not on equal footing with the
other three columns.

\textbf{Task-level critics.} Our verifier judges whether a click satisfies an instruction, not whether an action advances a task; a correct click on the correct element can still be the wrong move in a multi-step trajectory.
Composing correctness-aware grounding verification with task-level progress critics~\cite{guicriticr1, osoracle, osthemis} is the natural next step. Whether such critics exhibit the same plausibility bias is suggested by concurrent evidence~\cite{bbcritic} but not established by our experiments.

\textbf{Scope of the diagnosis.} Our evidence rests on one benchmark family, five grounders, and one verifier interface. The transfer result ($0.826$ on
ScreenSpot-v2) supports generality of the learned signal rather than
universality of the bias measurements themselves, and that UI-TARS \new{rejects more than half of its wrong predictions} while the other four do not shows plausibility bias is a tendency rather than a law. The five grounders also predate the most recent generation of GUI agents. \new{The zero-shot model of \cref{ssec:diag_control} differs from the verifier in architecture and scale; supervision is isolated by the easy-negative control of \cref{app:cost}, which changes only the negatives.} We release the probing protocol and per-fold splits so the audit can be re-run on any verifier.

\end{document}